\documentclass[10pt,twocolumn,letterpaper]{article}

\usepackage[pagenumbers]{cvpr} 

\usepackage{cuted}    
\usepackage{currfile} 
\usepackage{caption}  
\usepackage{colortbl}

\definecolor{cvprblue}{rgb}{0.21,0.49,0.74}
\usepackage[pagebackref,breaklinks,colorlinks,allcolors=cvprblue]{hyperref}

\def\confName{CVPR}
\def\confYear{2027}

\title{Splatialize: Lifting Monocular Video to Real-Time Spatial Video in Minutes}

\author{Jiahao Liu \qquad Yihao Chen \qquad Guo Wang \qquad Lu Qi$^{*}$\\
Insta360 Research}

\definecolor{bestc}{HTML}{F4A6A6}
\definecolor{secondc}{HTML}{FBCB9C}
\definecolor{thirdc}{HTML}{FDF1A6}
\newcommand{\fst}[1]{\cellcolor{bestc}#1}
\newcommand{\snd}[1]{\cellcolor{secondc}#1}
\newcommand{\trd}[1]{\cellcolor{thirdc}#1}
\begin{document}
\twocolumn[{%
\renewcommand\twocolumn[1][]{#1}%
\maketitle
\vspace{-1.8em}
\begin{center}
\includegraphics[width=\linewidth]{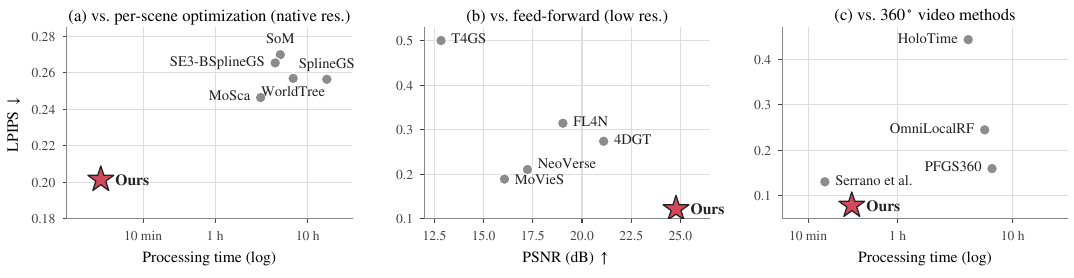}
\captionof{figure}{\textbf{Quality versus cost against three families of methods.}
  LPIPS at held-out views (lower is better) against (a)~per-scene optimization, versus processing time, and (b)~feed-forward methods, versus PSNR, averaged over NVIDIA and N3DV at native and low resolution, respectively;
  (c)~360$^\circ$ video methods, versus processing time, on Synth360.
  Our method is the only one in the best corner of every panel.}
\label{fig:teaser_plots}
\end{center}
\vspace{0em}
}]
{\renewcommand{\thefootnote}{*}\footnotetext{Corresponding author.}}

\begin{figure*}[t!]
\centering
\includegraphics[width=\linewidth]{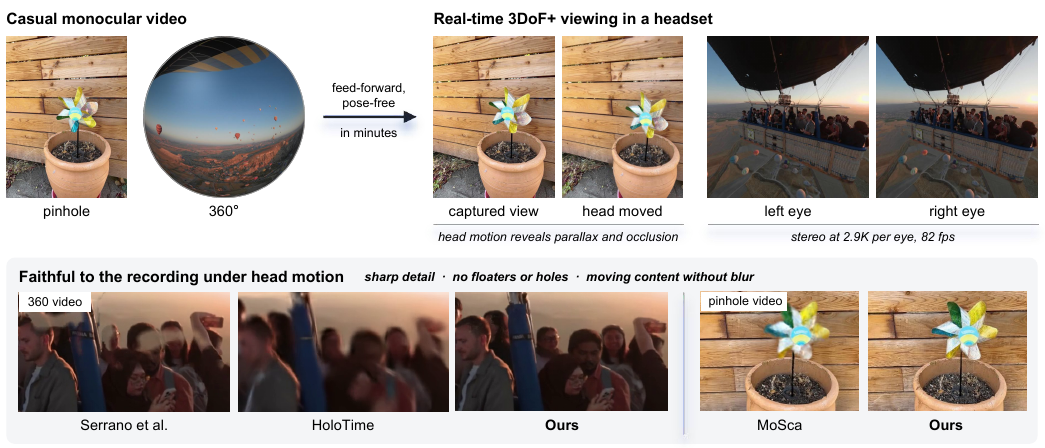}
\captionof{figure}{\textbf{From a casual monocular video to real-time limited 6DOF viewing.}
  Given a pinhole or 360$^\circ$ video without camera poses, our method builds a 4D Gaussian representation and renders it in stereo at headset resolution in real time.
  \emph{Top:} as the head moves away from the captured viewpoint, the view shows correct motion parallax and occlusion, and each eye receives its own view (2.9K per eye, 82\,fps).
  \emph{Bottom:} the same displaced view rendered by baseline methods and ours.
  Our result stays faithful to the recording: details remain sharp, disoccluded regions show no floaters or holes, and moving content is not blurred.}
  \label{fig:teaser}
\end{figure*}

\begin{abstract}
Head-mounted displays let viewers move their heads inside a recorded scene, yet most videos are monocular and offer no motion parallax. We present \textbf{Splatialize}, a training-free and pose-free method that lifts a monocular pinhole or 360$^\circ$ video of any length to a 4D Gaussian representation for limited 6-DOF viewing in minutes, and plays it back in stereo at headset resolution in real time. A feed-forward Gaussian predictor runs only on keyframes, every Gaussian then follows a trajectory obtained by chaining dense optical flow between keyframes and compressed into a low-rank basis. A depth-consistency correction moves every Gaussian by a global scale and a smooth, bounded field, so that independent monocular predictions agree across frames. To evaluate monocular 360$^\circ$ video quantitatively, we introduce Synth360, a synthetic dataset with ground-truth views at nearby viewpoints. Experiments on pinhole and panoramic benchmarks show that our method delivers higher visual quality than existing approaches, while running orders of magnitude faster than per-scene optimization and supporting stereo rendering on VR headsets at over 80 FPS.
\end{abstract}

\vspace{-6pt}
\section{Introduction}
\label{sec:intro}

Head-mounted displays, and the spatial video that phones and headsets now record and play back, have made stereoscopic viewing commonplace. Fully immersive viewing asks for more than a fixed stereo pair: each eye sees its own view, and as the viewer turns and moves the head, depth and occlusion change as they would in the real scene. However, most videos people record are monocular. What these viewers need is limited 6-DOF (also known as 3DoF+): the viewer rotates freely and moves the head by a few to a few tens of centimeters, and the scene must answer with correct motion parallax and occlusion. This range is small, but it covers how seated viewers actually move, and motion parallax within it is what makes VR content comfortable and convincing~\cite{thatte2018towards,serrano2019motion}. Spatial resolution matters as much as parallax. A headset spreads the image over a field of view of roughly $100^\circ$ in front of each eye, so a scene reconstructed at a few hundred pixels looks clearly blurry when it is watched back, and this loss of sharpness by itself reduces immersion. Only a reconstruction that keeps the full resolution of the recorded video looks real and immersive in a headset. We therefore ask: \emph{can an ordinary monocular video, pinhole or 360$^\circ$, be turned into limited 6-DOF content that is faithful to what was filmed, with its true depth relations and the occlusions they imply, at the full resolution of the input, computed in minutes and rendered in real time at headset resolution?}

Existing approaches each meet only some of these requirements. 2D-to-stereo conversion~\cite{zhao2024stereocrafter,shvetsova2025m2svid} outputs a fixed stereo pair with no parallax when the head moves. Per-scene dynamic reconstruction~\cite{wang2024shape,lei2025mosca} needs camera poses and hours of optimization per scene, while feed-forward dynamic Gaussian models~\cite{lin2025movies,xu20254dgt,yang2026neoverse} are fast but work at low resolution and leave holes as the head moves. Generative world models~\cite{bahmani2025lyra,hunyuanworld2025} fill every view, but slowly, and show a plausible scene rather than the recorded one. Monocular 360$^\circ$ video has received even less attention: layered depth-mesh methods~\cite{serrano2019motion} render in real time but with obvious artifacts in occluded regions, and single-panorama methods~\cite{waidhofer2022panosynthvr,reyarea2025360} are static and slow.

\begin{figure*}[t]
\centering
\includegraphics[width=\linewidth]{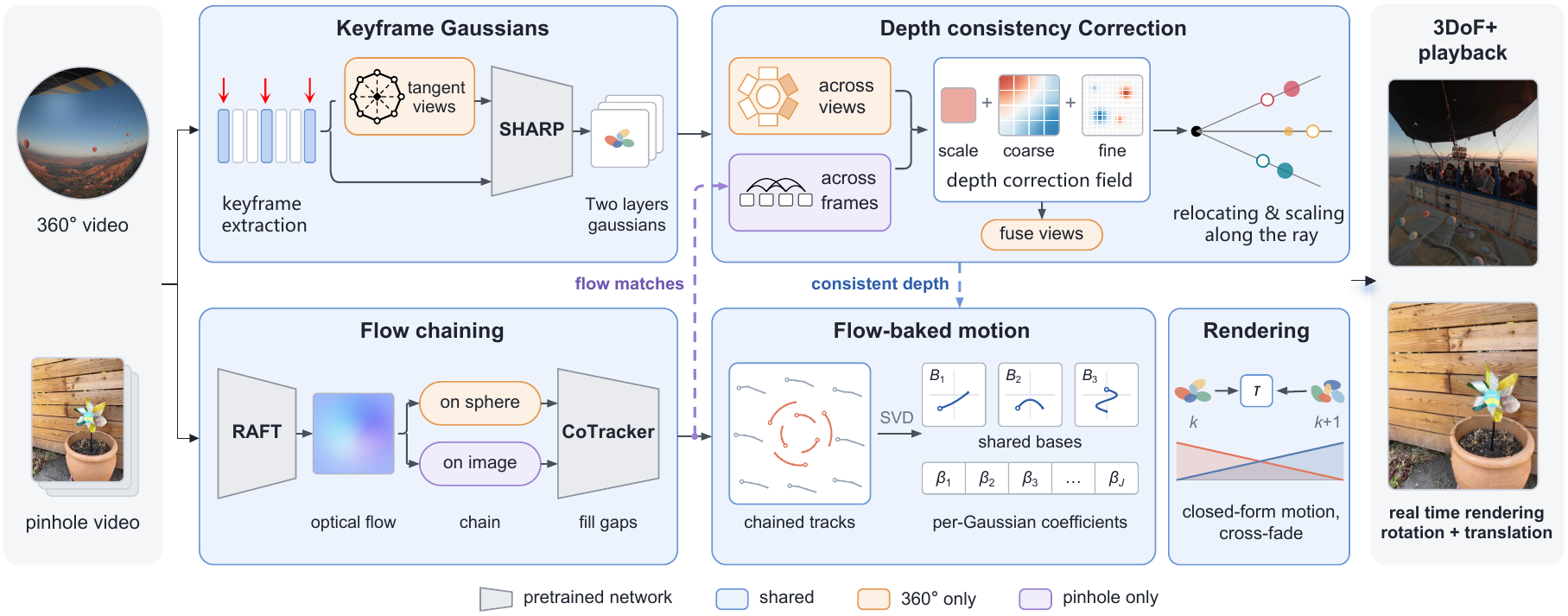}
\caption{\textbf{Overview.}
Given a monocular pinhole or 360$^\circ$ video without camera poses, our pipeline builds a 4D Gaussian representation for real-time limited 6-DOF playback. Most modules are shared by both camera types (blue); only a few steps are specific to 360$^\circ$ video (orange) or to pinhole video (purple).
\textbf{Keyframe Gaussians:} SHARP predicts Gaussians on every $m$-th frame; a panoramic frame is first split into tangent views.
\textbf{Flow chaining:} RAFT flow is chained through the in-between frames, on the image plane or on the sphere, and CoTracker fills broken chains.
\textbf{Depth-consistency correction:} predictions that see the same surface, overlapping views of a panorama or keyframes at several temporal distances, are paired, and a global scale and a coarse and a fine grid are fitted jointly. The resulting depth-correction field relocates and rescales every Gaussian along its own ray; panoramic views are then fused.
\textbf{Flow-baked motion:} the chained tracks of a keyframe are decomposed by SVD into a few shared basis trajectories, and each Gaussian keeps only its coefficients.
\textbf{Rendering:} at any time $\tau$, the two neighboring keyframes are moved in closed form and cross-faded.}
\label{fig:pipeline}
\end{figure*}

Our starting point is the observation that limited 6-DOF is a \emph{short-baseline} problem, and that for a single image, after a line of work on single-image 3D photography~\cite{shih20203d,kopf2020one}, it is already solved by recent feed-forward Gaussian predictors~\cite{szymanowicz2025flash3d,mescheder2025sharp}. SHARP~\cite{mescheder2025sharp} regresses about 1.2\,M metric 3D Gaussians in two depth layers from one image in under a second, with occluded content filled for small viewpoint changes. What it does not provide is \emph{time}. Running it independently on every frame is expensive, in computation and even more in storage. More seriously, it is inconsistent over time: each frame's depth is an independent monocular estimate, so the scene's scale jumps from frame to frame. Under even a few centimeters of head motion the parallax jitters, the whole scene appears to breathe in stereo, and fine texture flickers.

We present a training-free pipeline that turns SHARP into a 4D representation for monocular pinhole and 360$^\circ$ video, without camera poses and for input videos of any length. Three ideas make this possible. First, \emph{keyframe prediction with flow-baked motion}. SHARP runs only on keyframes, and every Gaussian is given a trajectory computed from dense flow chained through the in-between frames, and represented by a few coefficients of a low-rank basis shared by all Gaussians. Second, \emph{depth-consistency correction}. To make depth consistent across keyframes and, for 360$^\circ$ video, across the overlapping views of each panorama, we scale each Gaussian along its viewing ray by a smooth, bounded log-depth field, obtained by minimizing flow-guided reprojection and depth residuals between neighboring keyframes together with depth disagreement between overlapping views, which share their optical center. Third, \emph{real-time headset viewing}. Contribution-based pruning and a static background shared across keyframes reduce the Gaussians of each keyframe without visible loss in quality and the result plays in stereo at full headset resolution in real time, a level of interactivity that per-scene 4D reconstruction and generative methods do not reach. Finally, since no public dataset provides monocular dynamic 360$^\circ$ video with ground-truth views at nearby viewpoints, we build Synth360, a synthetic dataset that enables quantitative novel-view evaluation for 360$^\circ$ video.

We evaluate novel views at short baselines on three pinhole datasets and on Synth360. Compared with per-scene 4D reconstruction, our method renders sharper views with fewer floaters and holes, while processing a video in minutes instead of hours and with a fraction of the GPU memory. Compared with feed-forward dynamic models at the low resolution they support, it is also the best with almost no holes as the head moves. On 360$^\circ$ video, it outperforms baseline methods, most clearly on moving content, and its quality degrades gracefully as the eye leaves the capture position.

In summary, our contributions are:
\begin{itemize}
  \item A training-free, pose-free pipeline that lifts monocular pinhole and 360$^\circ$ video of any length to spatial video with binocular and motion parallax.
  \item Three techniques that make this pipeline work: a shared low-rank motion basis that moves Gaussians along optical flow, a depth-consistency correction that corrects per-frame monocular predictions over time and across the views of a panorama, and a compact representation that plays in stereo at headset resolution in real time, to our knowledge the first for dynamic monocular 360$^\circ$ video.
  \item Synth360, a synthetic dataset of dynamic 360$^\circ$ video with ground-truth views at nearby viewpoints, which enables quantitative novel-view evaluation for monocular 360$^\circ$ video.
\end{itemize}

\section{Related Work}
\label{sec:related}

\paragraph{Immersive video: from camera rigs to monocular 360$^\circ$ video.}
Stereo 360$^\circ$ video is recorded with camera rings and stitched into omnidirectional stereo (ODS) panoramas~\cite{anderson2016jump}, where each eye gets its own view but motion parallax is absent; adding depth to the ODS pair restores parallax only within a small range of head motion~\cite{thatte2016depth}. Light-field and volumetric capture reconstruct a whole viewing volume, at the price of tens of synchronized cameras~\cite{flynn2019deepview,pozo2019integrated,boyce2021mpeg}; multi-sphere images predicted from an ODS pair render such content in real time~\cite{attal2020matryodshka}. On the monocular side, Serrano \etal~\cite{serrano2019motion} add motion parallax to 360$^\circ$ video from a static camera with spherical mesh layers built from per-frame depth, occluded regions being extrapolated from other frames and inpainted, and Liu \etal~\cite{liu2026free} follow the same route with temporally consistent depth and video inpainting; their geometry comes from a per-frame depth map and their fill-in from no model of the scene, so artifacts become visible as soon as the head moves. For a single panorama, PanoSynthVR~\cite{waidhofer2022panosynthvr}, PERF~\cite{wang2024perf} and 360$^\circ$ 3D Photos~\cite{reyarea2025360} predict or optimize a static representation in tens of minutes, UniSHARP~\cite{song2026unisharp} extends SHARP to panoramas but still treats a single image, per-scene reconstruction from 360$^\circ$ video~\cite{choi2024omnilocalrf,lee2024odgs,zhuang2026pfgs360} recovers only the static scene, and generative methods~\cite{li20254k4dgen,zhou2025holotime} animate a panorama instead of reconstructing a recorded video. Our method handles dynamic monocular 360$^\circ$ video feed-forward, keeping its tangent views consistent with each other and over time.

\paragraph{Monocular video to stereo and spatial video.}
2D-to-3D conversion turns a monocular video into a stereo pair, first with networks that predict the second view directly~\cite{xie2016deep3d}, recently by warping with video depth and inpainting the disocclusions with video diffusion~\cite{zhao2024stereocrafter,shvetsova2025m2svid,lv2025spatialdreamer}, or by generating the second view end to end~\cite{xing2025stereoworld,geyer2025eye2eye}. The output is a fixed stereo pair for one interpupillary distance, with no motion parallax when the head moves, and most of these methods run far below real time. Mono2VR~\cite{dickson2025mono2vr} is closest to our setting: it reconstructs the static background and the dynamic foreground of a pinhole video separately for viewing in a headset, but preprocessing takes several minutes per second of video, and it does not handle 360$^\circ$ input.

\paragraph{Dynamic reconstruction from monocular video.}
Per-scene methods recover a 4D scene from monocular video with neural scene flow and dynamic image-based rendering~\cite{li2021neural,li2023dynibar} or with deformable Gaussians~\cite{wu20244dgs}; Shape of Motion~\cite{wang2024shape} and MoSca~\cite{lei2025mosca} describe the motion with a small set of shared motion bases or a sparse motion scaffold. They rely on camera poses from structure from motion, which often fails under large object motion, and take hours per scene. Feed-forward models predict dynamic Gaussians in minutes~\cite{liang2025feed,lin2025dgslrm,xu20254dgt,lin2025movies,wu2025streamsplat,yang2026neoverse}, but most of them need known camera poses, and they either reconstruct at low resolution or explain only what the input view sees, so holes appear as the head moves. Generative methods re-render the recorded video along new camera paths~\cite{yu2025trajectorycrafter,bai2025recammaster}, reconstruct 4D scenes from generated multi-view videos~\cite{wu2025cat4d}, or build explorable worlds~\cite{bahmani2025lyra,hunyuanworld2025}; they fill every disocclusion but take minutes per clip, therefore are rarely interactive. Moreover, they only show plausible rather than recorded content, with no guarantee of consistency across views or over time. Our motion representation follows the trajectory bases of non-rigid structure from motion~\cite{akhter2008nonrigid} and is closest to the shared bases of~\cite{wang2024shape,huang2024scgs}, but ours are obtained from chained optical flow, without camera poses or optimization.


\section{Method}
\label{sec:method}

\subsection{Overview}
\label{sec:overview}

Given a monocular video, pinhole or equirectangular (ERP), we build a 4D Gaussian representation that can be rendered in real time within the limited 6-DOF range, without estimating camera poses (\cref{fig:pipeline}). It consists of keyframe Gaussians predicted by SHARP on every $m$-th frame (\cref{sec:keyframe}); a closed-form trajectory for every Gaussian, reconstructed from dense optical flow (\cref{sec:motion}); a depth correction that makes the independent predictions agree (\cref{sec:depth}); and a set of components that complete occluded content and make the representation compact enough for real-time stereo playback (\cref{sec:additional}).

\paragraph{Views.}
SHARP takes a pinhole image, so we treat both kinds of input as sets of \emph{views} that share one optical center. A pinhole frame is a single view with intrinsics $\mathbf{K}$. A panoramic frame is cut into a set of overlapping tangent views, each with rotation $\mathbf{R}_v$ and intrinsics $\mathbf{K}_v$. All later steps are described per view, and we point out where the panoramic case differs.

\paragraph{SHARP.}
From a single image, SHARP~\cite{mescheder2025sharp} predicts $N=2\times768^2$ Gaussians $\mathcal{G}=\{(\boldsymbol\mu_i,\boldsymbol\Sigma_i,\mathbf{c}_i,\alpha_i)\}$ in metric camera space, two per output pixel in two depth layers, the second of which holds content behind occluding edges. Its renderings stay sharp, with occluded content filled for small viewpoint changes. For each Gaussian $i$, $\mathbf{p}_i$ denotes the pixel it projects to and $w_i=1/z_i$ its inverse depth.

\begin{figure}[t]
\centering
\includegraphics[width=\linewidth]{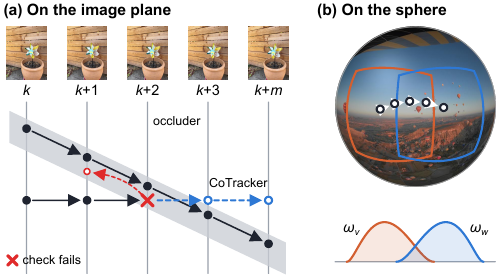}
\caption{\textbf{Flow chaining.} (a) On the image plane, each row follows one cell $\mathbf{p}_c(s)$ from keyframe $k$ to $k+m$. A cell on the moving occluder (gray band) is chained through all frames. A background cell is covered at $k+2$: the reverse flow from there leads back along the occluder, not to $\mathbf{p}_c(1)$, so the forward--backward check fails ($\times$) and the chain ends. CoTracker completes it (blue, dashed), so the cell does not inherit the occluder's motion. (b) For $360^\circ$ video, the flows of the tangent views $v$ and $w$ are fused into one field on the sphere, so a chain crosses the border between views without breaking. The view weights $\omega_v$ and $\omega_w$ (bottom) vanish toward the border of each view, where its flow is least reliable.}
\label{fig:chain}

\end{figure}

\subsection{Keyframe prediction}
\label{sec:keyframe}

We take every $m$-th frame as a keyframe and run SHARP on each of its views. To accelerate inference, we run SHARP in bfloat16 and compose the covariances directly on the GPU instead of the per-Gaussian decomposition. Where the two layers of a pixel lie within a few percent in depth, they describe the same surface and are merged into one Gaussian by opacity-weighted moment matching. Pixels with a real depth gap keep both Gaussians. For a panorama, the Gaussians of the overlapping views are fused once their depths have been corrected (\cref{sec:depth}), and the two layers are merged afterward. In the fusion, a Gaussian of view $v$ keeps the opacity $1-(1-\alpha_i)^{\omega_v \phi_i}$, where $\omega_v$ is normalized over the views and $\phi_i\in[0,1]$ measures its agreement in depth with the other views' Gaussians at the same location, so that overlapping views blend instead of stacking duplicate surfaces.

\begin{figure}[t]
\centering
\includegraphics[width=\linewidth]{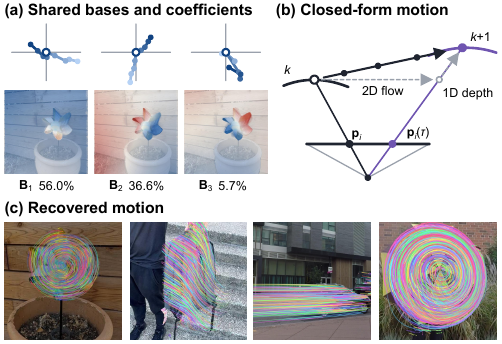}
\caption{\textbf{Flow-baked low-rank motion.} (a) The first three basis trajectories $\mathbf{B}_j$ of one keyframe (top; light to dark in time, ring at the keyframe) and the coefficient $\beta_{ij}$ of every Gaussian (bottom). The percentages give each basis's share of the motion; the first three of $J=6$ hold 98.3\%. (b) Between keyframes $k$ and $k+1$, the pixel of a Gaussian moves along its 2D flow path from $\mathbf{p}_i$ to $\mathbf{p}_i(\tau)$, while its inverse depth changes linearly along the ray, so that it lands on the surface predicted by keyframe $k+1$. The dots mark in-between frames. (c) Trails of the recovered motion.}
\label{fig:lowrank}

\end{figure}

\begin{figure*}[t]
\centering
\includegraphics[width=\linewidth]{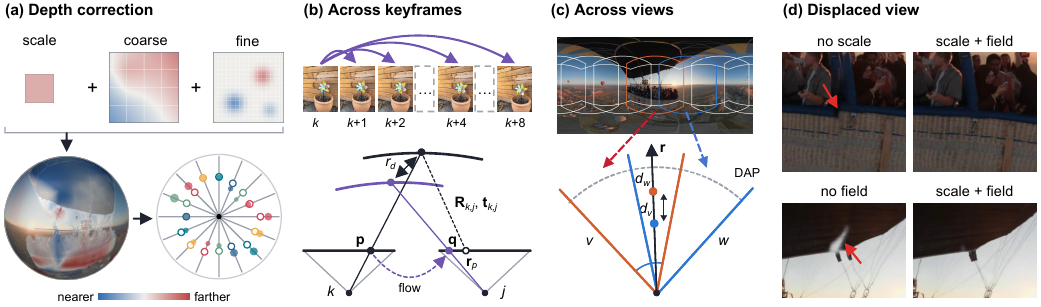}
\caption{\textbf{Depth-consistency correction.}
(a)~Each SHARP prediction is corrected by a global scale and a bounded log-depth field, the sum of a coarse and a fine grid.
The fitted field (blue: moved nearer, red: moved farther) moves every Gaussian along its own ray, from its predicted depth (ring) to its corrected depth (dot).
(b)~For pinhole video, keyframe $k$ is paired with multiple temporal intervals, so that scale errors cannot accumulate over long videos.
For a pair $(k,j)$, a flow correspondence $(\mathbf{p},\mathbf{q})$ is back-projected with the corrected depth of $k$ and transformed into $j$ by $(\mathbf{R}_{k,j},\mathbf{t}_{k,j})$; $\mathbf{r}_p$ is its distance to $\mathbf{q}$ in the image of $j$, and $r_d$ its log-depth difference to the surface predicted by $j$.
(c)~For 360$^\circ$ video, the tangent views $v$ and $w$ of one keyframe share their optical center, so along a ray $\mathbf{r}$ in their overlap (hatched) they see the same surface and their corrected depths $d_v$ and $d_w$ must agree.
The panoramic metric depth of DAP fixes the scale shared by all views.
(d)~Seen from a displaced eye, the uncorrected views split the basket at a seam (top, without the scale) and leave a floater at a view border (bottom, without the field); both artifacts (red arrows) disappear with the full correction.}
\label{fig:depth}
\end{figure*}

\subsection{Flow-baked low-rank motion}
\label{sec:motion}

SHARP provides Gaussians only at keyframes. Because its prediction is pixel-aligned, the 3D motion of a Gaussian needs no direct estimation: it splits into the 2D path of its pixel, obtained by chaining dense optical flow through the in-between frames, and a 1D motion along the viewing ray, modeled as a linear change of inverse depth toward each neighboring keyframe. Both are evaluated in closed form at render time.


\paragraph{Flow chaining.}
Let $\mathbf{p}_c$ be the center of cell $c$ of SHARP's output grid on keyframe $k$, which is frame $t_k$. We follow it forward through the $m$ frames up to the next keyframe with RAFT~\cite{teed2020raft} flow,
\begin{equation}
\mathbf{p}_c(s) = \mathbf{p}_c(s-1) + \mathbf{F}_s\big(\mathbf{p}_c(s-1)\big), \quad s = 1,\dots,m,
\label{eq:chain}
\end{equation}
where $\mathbf{F}_s$ is the optical flow from frame $t_k+s-1$ to frame $t_k+s$ and $\mathbf{p}_c(0)=\mathbf{p}_c$; the backward chain toward the previous keyframe ($s=-1,\dots,-m$) is built in the same way. Each step is verified by a forward--backward consistency check: following the reverse flow from $\mathbf{p}_c(s)$ must land within $\delta=2$ grid cells of $\mathbf{p}_c(s-1)$, and $\mathbf{p}_c(s)$ must stay inside the image. The chain ends at the first step at which the check fails; such breaks typically occur where the cell becomes occluded, leaves the image, or moves too fast for the flow to be reliable. Broken chains are completed with CoTracker3~\cite{karaev2024cotracker3}, so that background cells do not inherit the motion of an occluding foreground (\cref{fig:chain}a). We write $\mathbf{d}_c(s)=\mathbf{p}_c(s)-\mathbf{p}_c$ for the resulting way-points.

For panoramic keyframes, flow is computed in each tangent view, but a chain confined to one view would stop at its border. We therefore fuse the views' flows into a single field on the sphere. Chaining then follows \cref{eq:chain} on a grid of directions, with the forward--backward error measured as an angle. Projecting the chained directions back into each tangent view gives the way-points $\mathbf{d}_c(s)$ of its cells (\cref{fig:chain}b).

\paragraph{Low-rank trajectory basis.}
The pixel trajectories of all cells across a keyframe are not independent: much of the motion is camera motion shared by all cells, and the rest comes from a few independently moving objects. The motion of a keyframe is therefore low-rank. Following Shape of Motion~\cite{wang2024shape} and SC-GS~\cite{huang2024scgs}, which express complex dense motion with a small set of shared motion bases, we represent every trajectory as a combination of a few basis trajectories shared by all Gaussians of the keyframe; unlike them, we obtain the bases from the chained flow instead of optimizing them per scene. We stack the $2m$ way-points of each cell into $\mathbf{d}_c\in\mathbb{R}^{4m}$ and take the top $J$ right singular vectors of the matrix of all fully valid trajectories. These $J$ singular vectors form a basis $\{\mathbf{B}_j\}_{j=1}^{J}$ of basis trajectories shared by the whole keyframe, and each cell's trajectory is described by its projections onto them, the coefficients $\beta_{cj}=\mathbf{B}_j^\top\mathbf{d}_c$ (\cref{fig:lowrank}a).


Trajectories are defined on cells and follow the visible surface. To keep background Gaussians, such as those of SHARP's second layer, from being carried along by the motion of the foreground in front of them, each Gaussian $i$, projecting to $\mathbf{p}_i$ with inverse depth $w_i$, averages the coefficients of the cells $c$ in a $5\times5$ window with depth-aware weights
\begin{equation}
a_{ic} = \exp\!\Big(-\tfrac{1}{2}\|\mathbf{p}_i-\mathbf{p}_c\|^2\Big)\, \exp\!\Big(-\Big(\frac{w_i-w_c}{\epsilon\, w_i}\Big)^2\Big)\, \alpha_c ,
\end{equation}
where $w_c$ and $\alpha_c$ are the inverse depth and opacity rendered from the keyframe at cell $c$, and distances are measured in cells. The coefficients of Gaussian $i$ are then $\beta_{ij}=\sum_c a_{ic}\beta_{cj}/\sum_c a_{ic}$.

\paragraph{Depth along the trajectory.}
The end-point $\mathbf{q}=\mathbf{p}_c+\mathbf{d}_c(\pm m)$ of a chain lands on the neighboring keyframe $k\pm1$, whose SHARP depth gives the change of inverse depth $\Delta w_c^{\pm}=w_{k\pm1}(\mathbf{q})-w_k(\mathbf{p}_c)$. Where the end-point fails the forward--backward check, the point is occluded in the neighbor and keeps its depth, $\Delta w_c^{\pm}=0$. This change of inverse depth is attached to Gaussians with the same weights $a_{ic}$ and clamped relative to each Gaussian's own inverse depth, $|\Delta w_i^{\pm}|\le\eta\, w_i$. The clamp matters for occluded Gaussians: when no cell in the window lies at their depth, they inherit the depth change of the visible surface in front of them, which would otherwise pull distant background toward the camera.

\paragraph{Closed-form evaluation.}
At a time offset $\tau\in(-1,1)$ from keyframe $k$, Gaussian $i$ is placed at
\begin{equation}
\begin{aligned}
\mathbf{p}_i(\tau) &= \mathbf{p}_i + \textstyle\sum_{j=1}^{J} \beta_{ij}\,\mathbf{B}_j(\tau),\\
w_i(\tau) &= w_i + |\tau|\,\Delta w_i^{\pm},\\
\boldsymbol\mu_i(\tau) &= w_i(\tau)^{-1}\,\mathbf{K}^{-1}\big[\mathbf{p}_i(\tau)^\top, 1\big]^\top,
\end{aligned}
\label{eq:deform}
\end{equation}
where $\boldsymbol\mu_i(\tau)$ is the moved center (\cref{fig:lowrank}b). Here $\mathbf{B}_j(\tau)$ interpolates the basis trajectory linearly between its way-points at $\tau=s/m$ and vanishes at $\tau=0$, and the sign of $\Delta w_i^{\pm}$ follows the sign of $\tau$. Covariance and color are kept. Each Gaussian thus stores $J$ coefficients and the two inverse-depth changes $\Delta w_i^{\pm}$.

An intermediate frame is rendered from both neighboring keyframes, each moved to the frame's time by \cref{eq:deform} and cross-faded in opacity, so that one fades out as the other takes over. Moreover, the two copies stay at the same depth during the cross-fade.

\begin{table*}[t]
\centering
\small
\setlength{\tabcolsep}{3pt}
\resizebox{\linewidth}{!}{%
\begin{tabular}{l cccc cccc cccc}
\toprule
 & \multicolumn{4}{c}{NVIDIA} & \multicolumn{4}{c}{N3DV} & \multicolumn{4}{c}{DyCheck} \\
\cmidrule(lr){2-5}\cmidrule(lr){6-9}\cmidrule(lr){10-13}
Method
 & PSNR$\uparrow$ & SSIM$\uparrow$ & LPIPS$\downarrow$ & Hole$\downarrow$
 & PSNR$\uparrow$ & SSIM$\uparrow$ & LPIPS$\downarrow$ & Hole$\downarrow$
 & mPSNR$\uparrow$ & mSSIM$\uparrow$ & mLPIPS$\downarrow$ & Hole$\downarrow$ \\
\midrule
4DGT~\cite{xu20254dgt}           & \snd{19.16} & 0.493       & 0.392       & 0.053 & \snd{23.04} & \snd{0.804} & \snd{0.156} & 0.010 & \trd{14.50} & \trd{0.500} & \trd{0.426} & 0.096 \\
MoVieS~\cite{lin2025movies}      & 16.11       & \trd{0.630} & \snd{0.199} & 0.072 & 16.01       & \trd{0.775} & \trd{0.179} & 0.106 & 12.16       & 0.470       & \snd{0.416} & 0.267 \\
NeoVerse~\cite{yang2026neoverse} & 17.55       & \snd{0.667} & \trd{0.208} & 0.072 & 16.91       & 0.754       & 0.213       & 0.102 & 9.63        & 0.390       & 0.535       & 0.434 \\
T4GS~\cite{kim2026t4gs}          & 10.32       & 0.327       & 0.633       & 0.389 & 15.35       & 0.642       & 0.368       & 0.187 & 10.40       & 0.432       & 0.673       & 0.362 \\
FL4N$^\dagger$~\cite{hong2026fl4n} & \trd{19.13} & 0.432       & 0.304       & -- & \trd{18.93} & 0.559       & 0.325       & -- & \fst{15.55} & \fst{0.521} & 0.462       & -- \\
\midrule
\textbf{Splatialize (Ours)}      & \fst{24.24} & \fst{0.755} & \fst{0.142} & 0.000 & \fst{25.32} & \fst{0.859} & \fst{0.102} & 0.001 & \snd{15.32} & \fst{0.521} & \fst{0.410} & 0.174 \\
\bottomrule
\end{tabular}}
\caption{Comparison with feed-forward methods at low resolution: NVIDIA at $512{\times}288$, N3DV at $512{\times}384$, DyCheck at $360{\times}480$. Hole is not ranked; FL4N renders an implicit field without holes (--). Best, second and third results are highlighted in red, orange and yellow. $^\dagger$FL4N outputs no depth, so on NVIDIA and N3DV its translation scale is chosen per scene against the ground truth (in its favor); on DyCheck it uses the ground-truth poses.}

\label{tab:ffwd_lowres}
\end{table*}

\subsection{Depth-consistency correction}
\label{sec:depth}

Every set of Gaussians predicted by SHARP carries its independent monocular depth estimate. Two predictions that see the same surface, keyframes of a pinhole video or overlapping tangent views of a panorama, therefore place it at different depths. Seen from a displaced eye, the surface then appears twice, or its parallax jumps when playback switches from one prediction to the other (\cref{fig:depth}d). The disagreement has two parts. Monocular depth is ambiguous mostly in its overall scale, so each prediction is off by a global factor that changes from one prediction to the next; on top of it, the error varies smoothly across the image, for example between near and far content. We therefore correct each prediction $a$ with a global log-scale $s_a$ and a smooth, bounded log-depth field $g_a$ along its own rays, and estimate both together by minimizing an energy (\cref{fig:depth}a). Together, they account for overall scale differences between predictions and for spatially varying depth errors within each prediction. Each Gaussian is scaled about the optical center by the correction at its own projection,
\begin{equation}
\boldsymbol\mu_i \leftarrow e^{s_a + g_a(\mathbf{p}_i)}\boldsymbol\mu_i, \qquad \boldsymbol\Sigma_i \leftarrow e^{2(s_a + g_a(\mathbf{p}_i))}\boldsymbol\Sigma_i .
\label{eq:depth_apply}
\end{equation}
This moves every Gaussian along its own ray and scales it with its distance.

\paragraph{Correction field.} The correction field is described as
\begin{equation}
g_a(\mathbf{p}) = b \tanh\!\Big( \big( \mathcal{B}(\Theta^c_a, \mathbf{p}) + \mathcal{B}(\Theta^f_a, \mathbf{p}) \big) / b \Big),
\end{equation}
where $\Theta^c_a$ and $\Theta^f_a$ are a coarse and a fine grid, $\mathcal{B}$ is bilinear interpolation, and the bound $b$ limits the field to a factor of $e^{\pm b}$.
The scales and the fields of all predictions minimize the energy
\begin{equation}
E = E_s + E_c + E_r .
\label{eq:depth_energy}
\end{equation}
The scale term $E_s$ compares whole predictions $a$ and $a'$ at different frames or different views in one panoramic frame,
\begin{equation}
E_s = \sum_{(a,a')} \gamma_{aa'}\, \rho\big( s_a - s_{a'} - \ell_{aa'} \big),
\label{eq:scale_energy}
\end{equation}
where $\ell_{aa'}$ is the relative scale of two predictions, estimated from their correspondences, $\gamma_{aa'}$ its confidence, and $\rho$ a Huber penalty; where an absolute depth reference is available (in panoramic video), it adds terms of the same form. The correspondence term $E_c$ penalizes, with the same $\rho$, the remaining disagreement between corresponding points of two predictions after correction. The regularizer
\begin{equation}
E_r = \sum_a \lambda_1 \|\nabla\Theta_a\|^2 + \lambda_0 \|\Theta_a\|^2,
\end{equation}
where $\Theta_a$ denotes both grids of $g_a$, keeps each field smooth and close to zero. The field therefore corrects only what varies across the image, while an error that is uniform over a prediction is left to its scale, which $E_s$ ties to the other predictions.

We first minimize $E_s$ alone and start the joint minimization of $E$ from its solution. Pinhole and panoramic video differ only in which predictions are paired and how their correspondences are formed, as described next.

\paragraph{Across keyframes.}
For pinhole video, we pair keyframes at multiple temporal intervals (\cref{fig:depth}b): neighboring pairs enforce local depth consistency, while more distant pairs help prevent scale drift from accumulating over long videos. Correspondences $(\mathbf{p},\mathbf{q})$ are obtained from forward--backward consistent optical flow. For a pair $(k,j)$, we back-project $\mathbf{p}$ using its corrected depth, and transform it into keyframe $j$ using a rigid transform $(\mathbf{R}_{k,j},\mathbf{t}_{k,j})$. The geometric residuals measure disagreement in image position and log depth: $\mathbf{r}_p$ measures the difference between its projected image position and $\mathbf{q}$, while $r_d$ measures the difference between its log depth and the corrected log depth at $\mathbf{q}$. Both residuals are penalized with the Huber penalty $\rho$.

For keyframe pairs at different temporal intervals, we estimate their relative scales using a robust Umeyama fit~\cite{umeyama1991least}. We reject correspondences with large reprojection errors to reduce the influence of moving objects. We then solve for a consistent set of keyframe scales by matching their differences to these estimates, weighted by confidence. We first minimize $E_s$ to initialize the scales, then jointly optimize them with the local correction fields and temporary rigid transforms.

\paragraph{Across views.}
The tangent views of one panoramic keyframe share their optical center (\cref{fig:depth}c). In an overlap, two views look along the same ray $\mathbf{r}$ and see the same surface, so every overlap correspondence is an exact constraint. We enforce agreement between their corrected log-depths, giving greater weight to nearby surfaces, where depth errors cause larger parallax discrepancies. Overlap constraints determine depth only up to a common scale. We therefore anchor the corrected depths to the panoramic metric depth predicted by DAP~\cite{dap2025}, providing a shared scale reference across views and keyframes.

\begin{figure*}[t]
\centering
\makebox[\linewidth][l]{\makebox[0.9607in]{\small Input}\hspace{0.025in}\makebox[0.9607in]{\small MoVieS~\cite{lin2025movies}}\hspace{0.025in}\makebox[0.9607in]{\small NeoVerse~\cite{yang2026neoverse}}\hspace{0.025in}\makebox[0.9607in]{\small FL4N$^\dagger$~\cite{hong2026fl4n}}\hspace{0.025in}\makebox[0.9607in]{\small 4DGT~\cite{xu20254dgt}}\hspace{0.025in}\makebox[0.9607in]{\small \textbf{Ours}}\hspace{0.025in}\makebox[0.9607in]{\small GT}}\\[1pt]
\includegraphics[width=\linewidth]{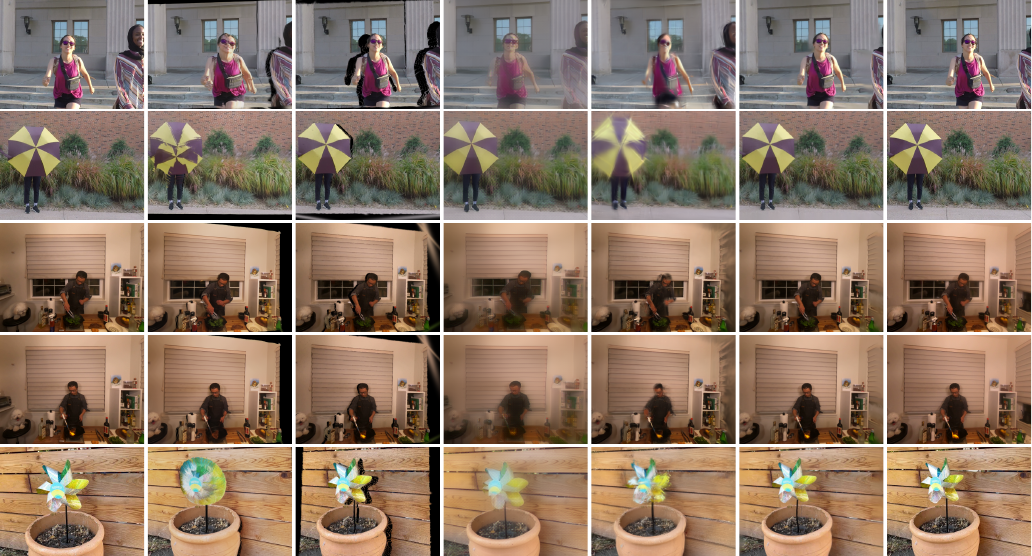}
\caption{Qualitative comparison with feed-forward methods at low resolution. From top to bottom: \textit{Jumping} and \textit{Umbrella} (NVIDIA), \textit{Cook spinach} and \textit{Flame steak} (N3DV), \textit{Paper windmill} (DyCheck). Input is the input frame, GT the held-out view at the same time.}
\label{fig:ffwd_qual}
\end{figure*}

\subsection{Occlusion completion and compact representation}
\label{sec:additional}

\paragraph{Cross-keyframe occlusion completion.}
A keyframe sees only part of the background behind its foreground, and when the eye moves, the rest is filled by SHARP's guess. Much of it, however, has been filmed in a neighboring keyframe. Using the consistent depth and the relative similarities of \cref{sec:depth}, we transform the static Gaussians of neighboring keyframes into the current keyframe and keep only those in regions that the current keyframe does not see. Nearer sources take precedence, and the borrowed Gaussians receive motion as in \cref{sec:motion}. Depth consistency is a prerequisite: without it, borrowed content would lie at a different depth from the current keyframe and produce double surfaces.

\paragraph{Contribution pruning.}
Many predicted Gaussians never become visible within the viewing range, for example SHARP's second layer behind surfaces that are never uncovered, or duplicates in the overlap of panoramic views. We score each Gaussian by its largest contribution to an image over a set of cameras $\mathcal{C}$ that covers the limited 6-DOF range,
\begin{equation}
\kappa_i = \max_{u \in \mathcal{C}} \sum_{\mathbf{p}} \alpha_i^u(\mathbf{p})\, T_i^u(\mathbf{p}),
\end{equation}
where $\alpha_i^u(\mathbf{p})\,T_i^u(\mathbf{p})$ is its blending weight at pixel $\mathbf{p}$ of camera $u$. The sum equals the gradient of the summed rendered image with respect to a constant color of the Gaussian, so one backward pass of the rasterizer per camera scores all Gaussians at once. Gaussians whose score is below a threshold are removed together with their motion.

\paragraph{Shared static background.}
Consecutive keyframes predict the static background anew. This costs storage, and fine texture, guessed differently in every keyframe, flickers at each switch. We divide the video into segments of $n_s$ keyframes and let the middle keyframe of each segment provide the static background for the whole segment. A pixel is static if its intensity stays close to its temporal median over the segment; a Gaussian is static if it projects into the dilated static region and its baked motion is negligible in image position and in inverse depth. Under camera motion few pixels are static, so this step leaves the keyframes unchanged.

\paragraph{Motion hole filling.}
When a near object moves fast, its Gaussians are carried away between keyframes and can leave pixels that no Gaussian covers. We fill them with the current keyframe rendered without motion, $I = I_\tau + (1 - A_\tau)\, I_0$, where $I_\tau$ and $A_\tau$ are the color and accumulated opacity of the moved keyframe.


\begin{table*}[t]
\centering
\small
\setlength{\tabcolsep}{3pt}
\resizebox{\linewidth}{!}{%
\begin{tabular}{l cccccc cccccc}
\toprule
 & \multicolumn{6}{c}{NVIDIA ($1920{\times}1080$)} & \multicolumn{6}{c}{N3DV ($2704{\times}2028$)} \\
\cmidrule(lr){2-7}\cmidrule(lr){8-13}
Method
 & PSNR$\uparrow$ & SSIM$\uparrow$ & LPIPS$\downarrow$ & Hole$\downarrow$ & Time$\downarrow$ & Mem.$\downarrow$
 & PSNR$\uparrow$ & SSIM$\uparrow$ & LPIPS$\downarrow$ & Hole$\downarrow$ & Time$\downarrow$ & Mem.$\downarrow$ \\
\midrule
SoM~\cite{wang2024shape} & 17.30 & 0.638 & 0.259 & 0.059 & \trd{3.3\,h} & \snd{18.2\,GB} & 17.31 & 0.810 & 0.281 & 0.079 & 6.8\,h & \fst{11.9\,GB} \\
MoSca~\cite{lei2025mosca} & \trd{19.37} & \snd{0.675} & \snd{0.228} & \snd{0.018} & \snd{2.4\,h} & 95.1\,GB & \trd{18.33} & \trd{0.828} & \trd{0.265} & \snd{0.055} & \snd{3.8\,h} & 94.7\,GB \\
WorldTree~\cite{wang2026worldtree} & 19.11 & \fst{0.679} & \snd{0.231} & 0.027 & 6.8\,h & 68.5\,GB & 18.03 & 0.822 & 0.283 & 0.063 & 7.1\,h & 75.8\,GB \\
SE3-BSplineGS~\cite{zhang2026learning} & 19.07 & 0.667 & 0.254 & \trd{0.022} & 4.3\,h & 94.7\,GB & 18.28 & 0.824 & 0.277 & \trd{0.057} & \trd{4.6\,h} & 94.5\,GB \\
SplineGS~\cite{park2025splinegs} & \snd{20.63} & 0.664 & 0.262 & 0.072 & 16.9\,h & \trd{38.9\,GB} & \snd{22.03} & \snd{0.861} & \snd{0.251} & 0.085 & 15.2\,h & \trd{45.1\,GB} \\
\midrule
\textbf{Splatialize (Ours)} & \fst{22.04} & \trd{0.674} & \fst{0.209} & \fst{0.000} & \fst{4\,min} & \fst{5.7\,GB} & \fst{24.82} & \fst{0.882} & \fst{0.194} & \fst{0.000} & \fst{3\,min} & \snd{12.9\,GB} \\
\bottomrule
\end{tabular}}
\caption{Comparison with per-scene optimization methods at native resolution. \emph{Time}: processing time per scene. \emph{Mem.}: peak GPU memory. Best, second and third results are highlighted in red, orange and yellow.}
\label{tab:perscene}
\end{table*}

\section{Experiments}
\label{sec:experiments}

\subsection{Evaluation protocol}
\label{sec:protocol}

A spatial video is watched from close to the capture position, so we evaluate novel views at short baselines: every method takes a monocular video, and ground truth comes from other synchronized cameras next to the input camera. For pinhole datasets, NVIDIA Dynamic Scenes~\cite{yoon2020novel} records each scene with a rig of 12 synchronized cameras. The whole video of cam09, up to 151 frames, is the input, and the nearest camera cam08 is evaluated. N3DV~\cite{li2022neural} provides six scenes of 300 frames at $2704{\times}2028$. The video of cam00 is the input, and cam05 and cam06 are used for evaluation. DyCheck~\cite{gao2022monocular} films with a moving handheld camera and evaluates two static cameras far from it, we use its seven scenes with held-out views and its covisibility masks. For $360^\circ$ video, we also introduce Synth360, a dataset of two indoor and two outdoor scenes, which we describe in detail in \cref{sec:exp_pano}.

We report PSNR, SSIM and LPIPS (AlexNet) on the full image, with uncovered pixels counted as black, and their masked versions on DyCheck. \emph{Hole} is the fraction of pixels with rendered opacity below 0.5. All experiments run on one NVIDIA H20 GPU.

\subsection{Comparison with feed-forward methods}
\label{sec:exp_ffwd}

We compare with recent feed-forward methods that reconstruct a dynamic scene from monocular video: 4DGT~\cite{xu20254dgt}, MoVieS~\cite{lin2025movies}, NeoVerse~\cite{yang2026neoverse}, T4GS~\cite{kim2026t4gs} and FL4N~\cite{hong2026fl4n}. They are trained at low resolution and cannot process hight-resolution input, so in this experiment every method, including ours, takes the same downsampled video. We evaluate on NVIDIA, N3DV and DyCheck with the protocol of \cref{sec:protocol}.

Although our method is designed for high-resolution input, \cref{tab:ffwd_lowres} shows that at this low resolution it is still best in all metrics on NVIDIA and N3DV, by a wide margin. \Cref{fig:ffwd_qual} shows where the differences come from. MoVieS and NeoVerse place Gaussians only where the input camera saw the scene, so part of the image stays uncovered when the view moves away from the input camera, and NeoVerse also leaves black silhouettes where the background behind moving people is disoccluded. MoVieS also distorts fast-moving objects such as the umbrella and the windmill. FL4N renders an implicit field that never leaves holes, but its output is blurry throughout, and 4DGT smears moving objects and the image borders. Our keyframes contain a second layer of Gaussians behind the visible surfaces (\cref{sec:keyframe}), so our renderings leave almost no holes, and both the static background and the moving people stay sharp. DyCheck tests a different regime: its held-out cameras have a larger distance to the input camera, far beyond the range of head motion. All methods score low there. Our method keeps the observed content sharp, as the windmill in \cref{fig:ffwd_qual} shows, but it has no content for regions the input video never saw, which remain as holes.

\subsection{Comparison with per-scene optimization}
\label{sec:exp_perscene}

At native resolution, we compare with five per-scene optimization methods for monocular dynamic video: Shape of Motion (SoM)~\cite{wang2024shape}, MoSca~\cite{lei2025mosca}, WorldTree~\cite{wang2026worldtree}, SE3-BSplineGS~\cite{zhang2026learning} and SplineGS~\cite{park2025splinegs}. Each of them optimizes a dynamic Gaussian representation for a single video and fuses all of its frames, at a cost of hours of training per scene. Input and evaluation cameras follow \cref{sec:protocol}.

\begin{figure*}[t]
\centering
\makebox[\linewidth][l]{\small\makebox[0.9607in]{Input}\hspace{0.025in}\makebox[0.9607in]{MoSca~\cite{lei2025mosca}}\hspace{0.025in}\makebox[0.9607in]{WorldTree~\cite{wang2026worldtree}}\hspace{0.025in}\makebox[0.9607in]{SE3-BSplineGS~\cite{zhang2026learning}}\hspace{0.025in}\makebox[0.9607in]{SplineGS~\cite{park2025splinegs}}\hspace{0.025in}\makebox[0.9607in]{\textbf{Ours}}\hspace{0.025in}\makebox[0.9607in]{GT}}\\[1pt]
\includegraphics[width=\linewidth]{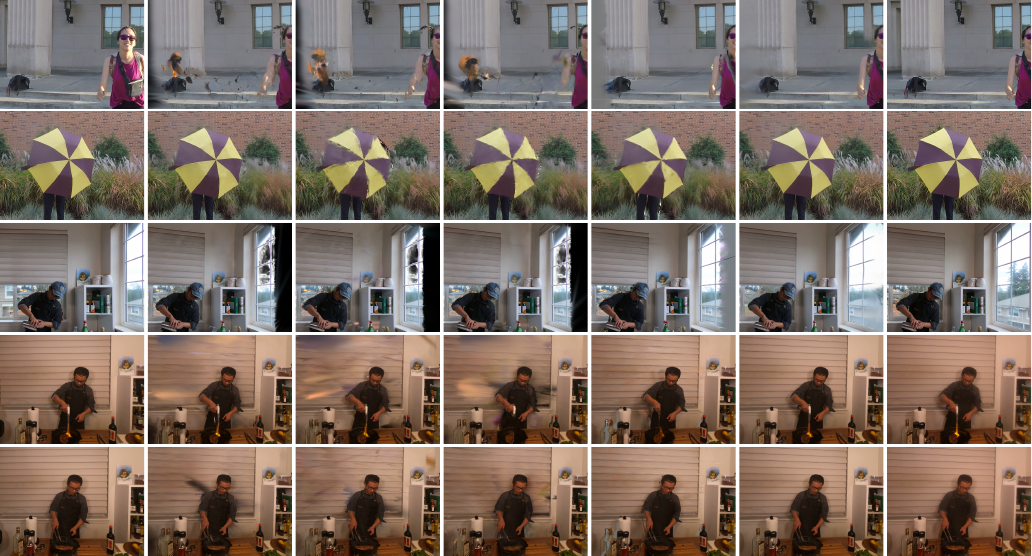}
\caption{Qualitative comparison with per-scene optimization methods at native resolution. From top to bottom: \textit{Jumping} and \textit{Umbrella} (NVIDIA), \textit{Coffee martini}, \textit{Flame steak} and \textit{Sear steak} (N3DV); every row shows the same image region of the input frame, of the renderings at the held-out view and of its ground truth.}
\label{fig:perscene_qual}
\end{figure*}

Our method achieves the best overall results on both datasets (\cref{tab:perscene}). \Cref{fig:perscene_qual} shows the artifacts of the per-scene methods at the held-out views. Floating fragments surround the moving person in \textit{Jumping}, and the umbrella in \textit{Umbrella} is distorted. On N3DV, the window blinds are smeared in \textit{Flame steak}, dark streaks run across the cook in \textit{Sear steak}, and black regions appear in the window of \textit{Coffee martini} and along the image borders. SplineGS shows fewer of these artifacts but smears parts of the static background, such as the pillar and the bag in \textit{Jumping}. Our renderings keep both the static background and the moving content sharp, and leave no holes. Moreover, the per-scene methods need hours of optimization per scene, and MoSca and SE3-BSplineGS nearly fill the 96\,GB of GPU memory. Our method processes a video in minutes, which is hundreds of times faster, with only 5.7\,GB of GPU memory on NVIDIA and 12.9\,GB at the higher resolution of N3DV.

\subsection{Comparison on 360$^\circ$ video}
\label{sec:exp_pano}

\paragraph{Synth360 dataset.}
No public dataset provides monocular dynamic 360$^\circ$ video together with ground-truth views from nearby viewpoints: existing multi-camera captures are either pinhole, or, like Google Immersive~\cite{broxton2020immersive}, cover only about $120^\circ\times90^\circ$ per camera. We therefore build Synth360, four dynamic scenes rendered in Blender (two indoor and two outdoor). Dynamic content consists of humans animated with Mixamo motions (walking, jogging, talking and gesturing) and rigid objects such as rolling balls, and the scenes cover a range of distances to the camera. Each scene is recorded by a camera rig that follows a handheld walking trajectory with sway, bob, slow yaw and small tilt jitter, for 240 frames at 30\,fps. The center camera of the rig provides the input video as $8192\times4096$ frames. Four further cameras fixed to the same rig, displaced by 10\,cm to the right, 10\,cm forward, 15\,cm back-right and 20\,cm to the left, render $4096\times2048$ ground truth for novel-view evaluation, which matches the head translation of seated limited 6-DOF viewing. For every camera we also export depth map and per-pixel dynamic masks.


\paragraph{Methods.}
Few methods reconstruct a dynamic scene from monocular 360° video. We compare with Serrano et al.~\cite{serrano2019motion}, who add motion parallax to 360° video with layered meshes built from per-frame depth, and with HoloTime~\cite{zhou2025holotime}, which turns a panoramic video into a 4D Gaussian scene. We also compare with two recent pose-free per-scene optimization methods, PFGS360~\cite{zhuang2026pfgs360} and OmniLocalRF~\cite{choi2024omnilocalrf}. They model only the static scene, but by fusing all frames they give the strongest reconstruction of the static background, and they show what per-scene optimization costs.

\begin{figure*}[t]
\centering
\makebox[\linewidth][l]{\hspace{14.4bp}\makebox[80.1bp]{\small Serrano \etal~\cite{serrano2019motion}}\makebox[80.1bp]{\small HoloTime~\cite{zhou2025holotime}}\makebox[80.1bp]{\small PFGS360~\cite{zhuang2026pfgs360}}\makebox[80.1bp]{\small OmniLocalRF~\cite{choi2024omnilocalrf}}\makebox[80.1bp]{\small \textbf{Ours}}\makebox[80.1bp]{\small GT}}\\[1pt]
\includegraphics[width=\linewidth,trim=0 5bp 0 27.6bp,clip]{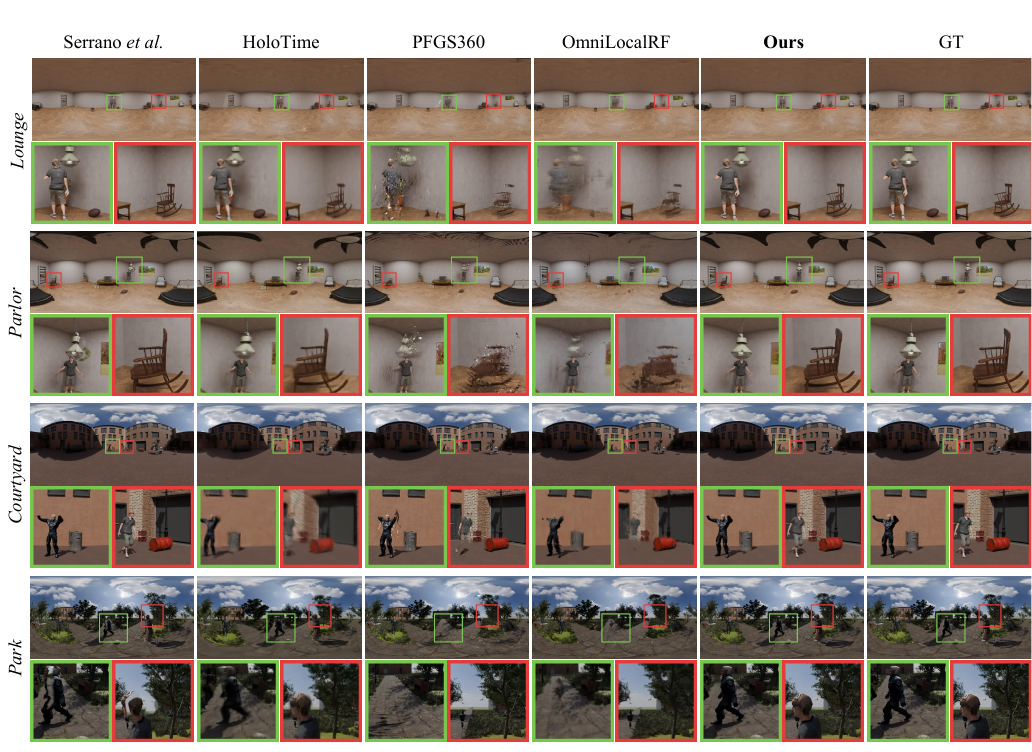}
\caption{Qualitative comparison on Synth360. One row per scene; each cell shows the full panorama at a displaced camera, with the zoomed regions outlined.}
\label{fig:pano_qual}
\end{figure*}

\paragraph{Results.}
Our method achieves the best LPIPS by a wide margin (0.079 against 0.131 for the next best method) and the best PSNR, and it is best on dynamic regions in both metrics (\cref{tab:pano}). The static-scene methods obtain the highest SSIM: fusing all frames gives them a clean static background, which covers most pixels. Moving content, however, is either removed or broken apart (\cref{fig:pano_qual}), and their dynamic-region PSNR is about 5\,dB below ours. The meshes of Serrano \etal stretch across depth discontinuities, so the background tears open behind moving people as soon as the viewpoint moves (\cref{fig:pano_qual}, \textit{Park}). HoloTime renders blurry views on every scene.

\begin{table}[t]
\centering
\small
\setlength{\tabcolsep}{4pt}
\resizebox{\linewidth}{!}{%
\begin{tabular}{l ccc cc cc}
\toprule
 & \multicolumn{3}{c}{Full image} & \multicolumn{2}{c}{Dynamic regions} & \multicolumn{2}{c}{Cost} \\
\cmidrule(lr){2-4}\cmidrule(lr){5-6}\cmidrule(lr){7-8}
Method & PSNR$\uparrow$ & SSIM$\uparrow$ & LPIPS$\downarrow$ & PSNR$\uparrow$ & LPIPS$\downarrow$ & Time$\downarrow$ & Mem.$\downarrow$ \\
\midrule
Serrano \etal~\cite{serrano2019motion}            & 28.21 & 0.777 & \snd{0.131} & \snd{23.09} & \snd{0.177} & \fst{14\,min} & \fst{3.3\,GB} \\
HoloTime~\cite{zhou2025holotime}                  & 24.31 & 0.765 & 0.443 & 19.56 & 0.513 & \trd{4.1\,h} & 35.1\,GB \\
PFGS360~\cite{zhuang2026pfgs360}       & \snd{30.23} & \fst{0.875} & \trd{0.160} & \trd{20.29} & \trd{0.434} & 6.6\,h & \snd{19.1\,GB} \\
OmniLocalRF~\cite{choi2024omnilocalrf} & \trd{29.86} & \snd{0.854} & 0.245 & 20.29 & 0.499 & 5.7\,h & 93.6\,GB \\
\midrule
\textbf{Splatialize (Ours)}                       & \fst{30.51} & \trd{0.841} & \fst{0.079} & \fst{25.56} & \fst{0.104} & \snd{24\,min} & \trd{22.3\,GB} \\
\bottomrule
\end{tabular}}
\caption{Novel-view comparison on Synth360. \emph{Dynamic regions}: metrics inside the dynamic masks. \emph{Cost}: total processing time including preprocessing and peak GPU memory. Best, second and third results are highlighted in red, orange and yellow.}
\label{tab:pano}
\end{table}

\subsection{Analysis}
\label{sec:exp_analysis}
\label{sec:exp_disp}\label{sec:exp_eff}\label{sec:exp_length}

\begin{figure*}[t]
\centering
\includegraphics[width=\linewidth]{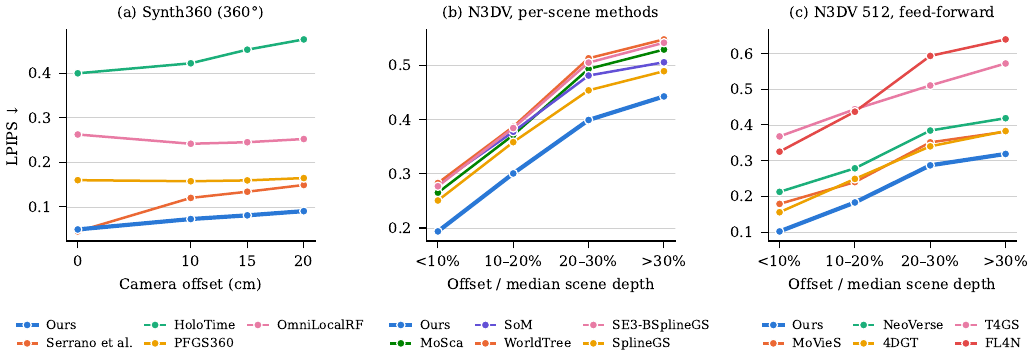}
\caption{Novel-view LPIPS versus distance to the input camera. (a)~Synth360, averaged over the four scenes; the 10\,cm point averages the right and forward cameras, and each distance comes with its own direction. (b)~N3DV at native resolution against per-scene reconstruction. (c)~N3DV at $512{\times}384$ against feed-forward methods. On N3DV, cameras are grouped by distance relative to the median scene depth, and each scene counts once per group.}
\label{fig:displacement}
\end{figure*}

\paragraph{Quality versus head displacement.}
A seated viewer moves the head by a few to a few tens of centimeters, so a spatial video should degrade gracefully as the eye leaves the capture position. \Cref{fig:displacement} plots LPIPS against the distance between the evaluated camera and the input camera. On Synth360, our error rises slowly, from 0.050 at the capture position to 0.091 at 20\,cm. Serrano \etal are close to us at the capture position, where their mesh reproduces the input frame, but their error more than doubles at 10\,cm. The error of the static-scene methods PFGS360 and OmniLocalRF hardly depends on the position but is high everywhere. On N3DV, our method is best at every distance, both against the per-scene methods of \cref{sec:exp_perscene} and against the feed-forward methods of \cref{sec:exp_ffwd}, and its margin persists beyond the limited 6-DOF range.

\paragraph{Efficiency.}
\Cref{tab:efficiency} summarizes the cost of our method. A 10\,s pinhole video at $2704{\times}2028$ is processed in 2.6 minutes, and an 8\,s 360$^\circ$ video at $8192{\times}4096$ in 24 minutes, since every keyframe is predicted for 18 tangent views. How much storage the shared static background (\cref{sec:additional}) saves depends on the camera. For the static camera of N3DV, 87\% of the pixels are static, and a keyframe keeps only its dynamic Gaussians, so 19\% of the predicted Gaussians remain. Under camera motion, as in Synth360, few pixels stay static and no background is shared (\cref{sec:additional}); contribution pruning then removes 18\% of the Gaussians. Rendering runs at headset resolution in real time, at 71\,fps for pinhole video and 72\,fps for 360$^\circ$ video in stereo with $2913{\times}2913$ pixels per eye, including the motion of every Gaussian.

\begin{table}[t]
\centering
\small
\setlength{\tabcolsep}{3pt}
\resizebox{\linewidth}{!}{%
\begin{tabular}{l cc cc c c}
\toprule
 & \multicolumn{2}{c}{Processing} & \multicolumn{2}{c}{Gaussians / keyframe} & & Stereo \\
\cmidrule(lr){2-3}\cmidrule(lr){4-5}
Input & Time & Mem. & Predicted & Kept & Static px & fps \\
\midrule
Pinhole, N3DV, 10\,s & 2.6\,min & 12.9\,GB & 0.6\,M & 19\% & 87\% & 71 \\
360$^\circ$, Synth360, 8\,s & 24\,min & 23.1\,GB & 11.1\,M & 82\% & -- & 72 \\
\bottomrule
\end{tabular}}
\caption{Cost of our method, averaged over the six N3DV scenes ($2704{\times}2028$, 300 frames) and the four Synth360 scenes ($8192{\times}4096$, 240 frames). \emph{Kept}: Gaussians that remain after contribution pruning and background sharing. \emph{Static px}: share of static pixels. \emph{Stereo fps}: rendering at $2\times2913{\times}2913$ pixels (100$^\circ$ per eye).}
\label{tab:efficiency}
\end{table}

\begin{table}[t]
\centering
\small
\setlength{\tabcolsep}{3pt}
\resizebox{\linewidth}{!}{%
\begin{tabular}{l cccc}
\toprule
 & \multicolumn{2}{c}{LPIPS$\downarrow$} & \multicolumn{2}{c}{Depth} \\
\cmidrule(lr){2-3}\cmidrule(lr){4-5}
Variant & Novel & In-betw.\ dyn. & $\delta_{10}\uparrow$ & Scale std$\downarrow$ \\
\midrule
\textbf{Full} & 0.113 & 0.104 & 0.510 & 3.2\% \\
\midrule
No depth correction & 0.143 & 0.110 & 0.400 & 6.2\% \\
Overlap scale only & 0.115 & 0.105 & 0.564 & 4.8\% \\
Scale + field, w/o DAP & 0.110 & 0.104 & 0.563 & 4.7\% \\
\midrule
w/o CoTracker completion & 0.113 & 0.112 & 0.510 & 3.2\% \\
Linear motion & 0.114 & 0.117 & 0.510 & 3.1\% \\
Quadratic motion & 0.114 & 0.112 & 0.510 & 3.2\% \\
Low-rank basis, $J=2$ & 0.114 & 0.114 & 0.510 & 3.2\% \\
\bottomrule
\end{tabular}}
\caption{Ablation on Synth360 \textit{Park}. $\delta_{10}$: share of pixels in the novel views whose depth, after one scale per frame, lies within 10\% of the ground truth. \emph{Scale std}: standard deviation over time of that scale at the input camera.}
\label{tab:abl_pano}
\end{table}

\begin{figure}[t]
\centering
\includegraphics[width=\linewidth]{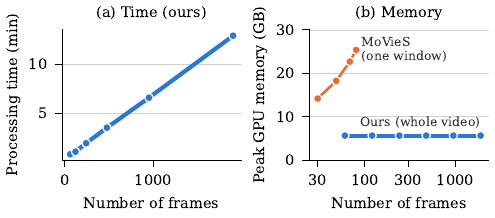}
\caption{Scaling with video length on DyCheck \textit{apple}. (a)~Processing time of our method. (b)~Peak GPU memory of our method over the whole video and of MoVieS over a single window of frames.}
\label{fig:length}
\end{figure}

\paragraph{Video length.}
SHARP runs on one keyframe at a time and motion is computed between neighboring keyframes, only the depth-consistency correction is solved jointly over all keyframes. We run it on the 475 frames of DyCheck \textit{apple} at $360{\times}480$, on its first 60 to 240 frames, and, to go further, on the clip played forward and backward up to 1900 frames. \Cref{fig:length} shows that the processing time grows linearly, at 0.41\,s per frame, and that the peak memory stays at 5.7\,GB for every length. Feed-forward methods, by contrast, process a fixed window of frames at once: the memory of MoVieS grows with the window, from 14\,GB for 30 frames to 25\,GB for 80, so longer videos have to be cut into independent windows. The depth-consistency correction also keeps the scale stable over the video. Comparing the depth of each keyframe with the iPhone sensor depth of DyCheck, the scale of the independent SHARP predictions varies by 4.7\% (standard deviation of the log-ratio) over the 475 frames and drifts by up to 14\% from the first keyframe; after correction it varies by 2.3\% and stays within 4.6\% of the first keyframe, with no growth over the length of the video (\Cref{fig:abl_drift}).

\subsection{Ablation study}
\label{sec:exp_ablation}

We ablate each component on one scene per setting, where it matters: Synth360 \textit{Park} for 360$^\circ$ video (\cref{tab:abl_pano}), and DyCheck \textit{apple} for pinhole video under camera motion (\cref{tab:abl_pinhole}). Besides novel-view quality at the held-out cameras (\emph{Novel}), we measure the in-between frames at the input camera (\emph{In-between}), which are real frames held out in time and therefore test the motion model, on Synth360 also within the dynamic masks only (\emph{dyn.}), and the consistency of the depth over time.

\begin{figure}[t]
\centering
\makebox[\linewidth][l]{\footnotesize\makebox[1.07in]{No depth correction}\hspace{0.02in}\makebox[1.07in]{\textbf{Ours}}\hspace{0.02in}\makebox[1.07in]{GT}}\\[1pt]
\includegraphics[width=\linewidth]{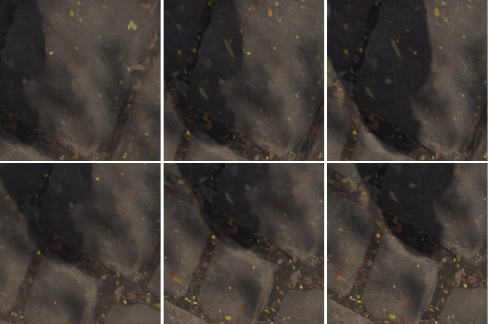}
\caption{Depth correction on Synth360 \textit{Park}, ground seen from displaced cameras. Without the correction, the tangent views disagree in depth, so the ground is blurred and its stone joints and shadow edges are shifted.}
\label{fig:abl_depth}
\end{figure}

\begin{figure}[t]
\centering
\includegraphics[width=\linewidth]{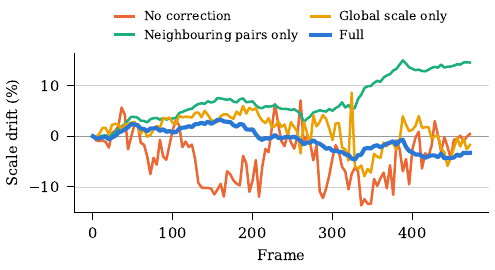}
\caption{Scale of every keyframe of DyCheck \textit{apple} against the iPhone sensor depth, relative to the first keyframe. Curves: no correction, neighboring pairs only, global scale only, and the full correction.}
\label{fig:abl_drift}
\end{figure}

\paragraph{Depth consistency.}
Without the correction, the tangent views of a panorama disagree in depth, and novel-view LPIPS on \textit{Park} rises from 0.113 to 0.143 (\cref{fig:abl_depth}), while the scale of the panorama fluctuates twice as much over time (6.2\% instead of 3.2\%). Overlap constraints alone already fix most of the disagreement within a panorama, but leave the scale free to fluctuate from keyframe to keyframe (4.8\%). Anchoring to DAP is what keeps the scale stable over time: without it, single frames are marginally better, but the scale varies by 4.7\%. For pinhole video, the correction improves novel views on \textit{apple} and bounds the scale drift. \Cref{fig:abl_drift} shows why keyframes have to be paired at several temporal intervals: with neighboring pairs only, small scale errors accumulate to 14\% over the clip, as much as without any correction, whereas the full correction stays within 5\%. On this clip the depth field alone, without the separate global scale, performs on par with the full correction (scale variation 1.5\% against 2.3\%, same novel-view quality), so the gain comes from the jointly optimized field and the multiple intervals.

\paragraph{Number of tangent views.}
By default, each panorama is cut into 18 overlapping tangent views with a field of view of $72^\circ$. \Cref{tab:abl_views} compares this layout with the six non-overlapping faces of a cube map and with 8 and 14 overlapping views. Every view is predicted at $1536{\times}1536$ pixels, so a narrower view also has a higher angular resolution. Both overlap and resolution matter: at the same $90^\circ$ field of view, overlapping views lower novel-view LPIPS from 0.129 (6 views) to 0.114 (14 views). The wide $105^\circ$ views of the 8-view layout lose detail despite their overlap, and the narrower views of our layout give the sharpest in-between frames. More views cost processing time, memory and rendering speed, but 18 views still render in stereo at headset resolution at 71\,fps.

\begin{figure}[t]
\centering
\makebox[\linewidth][l]{\footnotesize\makebox[0.634in]{Linear}\hspace{0.02in}\makebox[0.634in]{Quadratic}\hspace{0.02in}\makebox[0.634in]{$J=2$}\hspace{0.02in}\makebox[0.634in]{\textbf{Ours}}\hspace{0.02in}\makebox[0.634in]{GT}}\\[1pt]
\includegraphics[width=\linewidth]{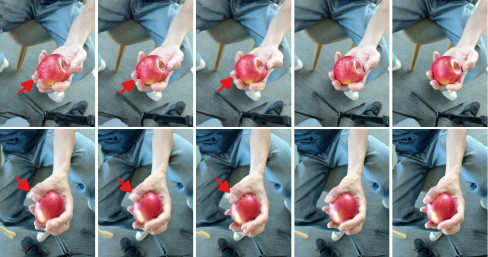}
\caption{Motion model on DyCheck \textit{apple}: in-between frames at the input camera, halfway between two keyframes. Polynomial trajectories and a basis of $J=2$ misplace the hand and leave artifacts on the fingers (red arrows); our basis of $J=6$ matches the held-out frame.}
\label{fig:abl_motion}
\end{figure}

\paragraph{Motion model.}
The motion components mainly affect the in-between frames. Without CoTracker filling broken chains, the in-between error rises from 0.104 to 0.112 on the dynamic regions of \textit{Park}. We compare our learned basis ($J=6$) with polynomial trajectories fitted per Gaussian to the same chained flow: linear motion, a constant velocity with two coefficients, and quadratic motion, velocity and acceleration with four. Per Gaussian, the three models thus store two, four and six motion coefficients, while the $J$ basis trajectories are shared by all Gaussians of a keyframe. Storage is dominated by the Gaussians themselves, their position, covariance, color and opacity, so a few more motion coefficients barely change the total. Yet the polynomials fall clearly behind on the in-between frames (\cref{fig:abl_motion}). With only a handful of coefficients per Gaussian, our basis gains 5.0\,dB and 3.4\,dB over the linear and quadratic fits on \textit{apple}, and on \textit{Park} it lowers the error of moving content from 0.117 and 0.112 to 0.104. With the same two coefficients as the linear fit, a learned basis of $J=2$ is 2.1\,dB better and on \textit{apple} matches the quadratic fit, which needs four. Novel views change little, since the motion model only affects the frames between keyframes. The keyframe interval trades quality against cost: an interval of two frames improves the in-between frames at twice the storage, and an interval of eight halves the storage at 25.65\,dB and 0.120.



\begin{table}[t]
\centering
\footnotesize
\setlength{\tabcolsep}{3pt}
\begin{tabular}{l c cc cc c}
\toprule
 & & \multicolumn{2}{c}{LPIPS$\downarrow$} & \multicolumn{2}{c}{Processing} & Stereo \\
\cmidrule(lr){3-4}\cmidrule(lr){5-6}
Views & FoV & Novel & In-between & Time & Mem. & fps$\uparrow$ \\
\midrule
6 (cube map) & $90^\circ$ & 0.129 & 0.082 & \fst{9.0\,min} & \fst{15.2\,GB} & \fst{138} \\
8 & $105^\circ$ & 0.125 & 0.087 & 12.3\,min & 16.6\,GB & 107 \\
14 & $90^\circ$ & 0.114 & 0.069 & 19.6\,min & 21.1\,GB & 82 \\
\textbf{18 (ours)} & $72^\circ$ & \fst{0.113} & \fst{0.057} & 23.8\,min & 22.3\,GB & 71 \\
\bottomrule
\end{tabular}
\caption{Number of tangent views on Synth360 \textit{Park}. \emph{Processing}: time and peak GPU memory. \emph{Stereo fps}: rendering at $2\times2913{\times}2913$ pixels (100$^\circ$ per eye).}
\label{tab:abl_views}
\end{table}

\begin{table}[t]
\centering
\small
\setlength{\tabcolsep}{3pt}
\resizebox{\linewidth}{!}{%
\begin{tabular}{l cc c cc c}
\toprule
 & \multicolumn{2}{c}{In-between} & Novel & \multicolumn{2}{c}{Scale vs.\ sensor} & \\
\cmidrule(lr){2-3}\cmidrule(lr){4-4}\cmidrule(lr){5-6}
Variant & PSNR$\uparrow$ & LPIPS$\downarrow$ & mLPIPS$\downarrow$ & Std$\downarrow$ & Max dev.$\downarrow$ & Storage \\
\midrule
\textbf{Full} & 27.57 & 0.100 & 0.522 & 2.3\% & 4.6\% & 3.6\,GB \\
\midrule
No depth correction & 27.59 & 0.099 & 0.542 & 4.7\% & 13.7\% & 3.6\,GB \\
Global scale only & 27.60 & 0.099 & 0.541 & 3.2\% & 8.6\% & 3.6\,GB \\
Depth field only & 27.57 & 0.100 & 0.521 & 1.5\% & 5.4\% & 3.6\,GB \\
Neighboring pairs only & 27.56 & 0.100 & 0.524 & 4.2\% & 15.0\% & 3.6\,GB \\
\midrule
w/o CoTracker completion & 27.09 & 0.104 & 0.522 & 2.3\% & 4.6\% & 3.6\,GB \\
Linear motion & 22.59 & 0.164 & 0.532 & 2.3\% & 4.6\% & 3.0\,GB \\
Quadratic motion & 24.19 & 0.133 & 0.528 & 2.3\% & 4.6\% & 3.3\,GB \\
Low-rank basis, $J=2$ & 24.66 & 0.133 & 0.527 & 2.3\% & 4.6\% & 3.0\,GB \\
Keyframe interval 2 & 28.71 & 0.090 & 0.523 & 2.1\% & 5.0\% & 7.1\,GB \\
Keyframe interval 8 & 25.65 & 0.120 & 0.519 & 0.9\% & 2.8\% & 1.8\,GB \\
\bottomrule
\end{tabular}}
\caption{Ablation on DyCheck \textit{apple} ($360{\times}480$, 475 frames, moving camera). \emph{Scale vs.\ sensor}: median ratio of the rendered depth of each keyframe to the iPhone sensor depth, standard deviation of its logarithm and maximum deviation from the first keyframe. \emph{Storage}: keyframe Gaussians and baked motion.}
\label{tab:abl_pinhole}
\end{table}

\section{Limitations}
\label{sec:limitations}

Our method targets the short baselines novel view synthsis. It does not invent content that the video never shows: behind occluders, the views are completed by SHARP's second layer and by neighboring keyframes, and when the eye moves far from the capture position, as for the held-out cameras of DyCheck, the missing regions remain as holes (\cref{sec:exp_ffwd}). Generative completion could fill them, at the cost of speed and of faithfulness to the recording. The geometry and the occluded content of each keyframe are monocular guesses. The depth correction makes their depths agree but not their texture, so under camera motion, where no static background is shared, fine texture can still change when playback switches keyframes. Motion is taken from optical flow, and the depth of a Gaussian changes linearly between keyframes, which captures fast motion toward or away from the camera only coarsely. Finally, the representation is much larger than the input video, 3.6\,GB for the 475 frames of DyCheck \textit{apple}, so streaming will require further compression.

\section{Conclusion}
\label{sec:conclusion}

We presented Splatialize, a method that lifts monocular pinhole and 360$^\circ$ video to 4D Gaussians for limited 6-DOF viewing, without training or camera poses. Gaussians are predicted feed-forward only on keyframes and, in the frames between them, follow trajectories obtained by chaining optical flow and compressed into a low-rank basis. A depth-consistency correction, a global scale and a smooth, bounded field along each Gaussian's ray, makes the independent predictions agree across keyframes and across the views of a panorama. We also introduced Synth360, a synthetic dynamic 360$^\circ$ dataset with ground truth at nearby viewpoints. On pinhole and 360$^\circ$ benchmarks, Splatialize renders better novel views than per-scene optimization, feed-forward and 360$^\circ$ video methods, takes minutes rather than hours per video, and renders both eyes at headset resolution in real time.

{
    \small
    \bibliographystyle{ieeenat_fullname}
    \bibliography{main}
}

\end{document}